\documentclass[journal,twoside,web]{ieeecolor}
\usepackage{generic}
\usepackage{cite}
\usepackage{amsmath,amssymb,amsfonts}
\usepackage{algorithmic}
\usepackage{graphicx}
\usepackage{algorithm,algorithmic}
\usepackage{hyperref}
\hypersetup{hidelinks=true}
\usepackage{textcomp}
\usepackage{booktabs,tabularx}
\usepackage{pifont}
\usepackage{multirow}

\newcommand{\cmark}{\ding{51}}
\newcommand{\xmark}{\ding{55}}
\newtheorem{definition}{Definition}
\newtheorem{proposition}{Proposition}

\def\BibTeX{{\rm B\kern-.05em{\sc i\kern-.025em b}\kern-.08em
    T\kern-.1667em\lower.7ex\hbox{E}\kern-.125emX}}
\begin{document}
\title{Causality-Inspired Learning for Synthetic Lethality Prediction in Human Cancers via Functional Perturbation Responses}

\author{Xuexin Chen, Ruichu Cai, \IEEEmembership{Senior Member, IEEE},  
Jie Zheng, and Min Wu$^\star$
\thanks{This research was supported in part by the National Natural Science Foundation of China (Grant Nos. 62606109, 62572321 and U24A20233), Guangdong Basic and Applied Basic Research Foundation (Grant No. 2025A1515110417), National Science and Technology Major Project (Grant No. 2026ZD0129900), Guangdong Provincial Key Laboratory of Media Convergence and Digital Creativity (Grant No. 2026B1212020003).}
\thanks{(Corresponding author: Min Wu.)}
\thanks{Xuexin Chen is with the School of Artificial Intelligence, 
Guangdong Polytechnic Normal University, Guangzhou 510665, China.}
\thanks{Ruichu Cai 
is with the School of Computer Science, Guangdong University of Technology, 
Guangzhou 510006, China, 
and also with the Guangdong Provincial Key Laboratory of Media Convergence and Digital Creativity, Guangzhou 510006, China. 
}
\thanks{Jie Zheng is with the School of Information Science and Technology, 
ShanghaiTech University, Shanghai 201210, China, and also with the 
Shanghai Clinical Research and Trial Center, ShanghaiTech University, 
Shanghai 201210, China.}
\thanks{Min Wu is with the Institute for Advanced Intelligence and Computing (IAIC), A*STAR, Singapore 138632 
(e-mail: wumin@a-star.edu.sg).}
}

\maketitle

\begin{abstract}
Synthetic lethality (SL) is a promising strategy for targeted cancer therapy, but experimental screening is costly and SL annotations remain incomplete, making it difficult for existing prediction methods to distinguish hidden SL pairs from non-SL ones. 
We adopt a causal perspective to derive a valid and distribution-free Boole--Fr\'echet (BF) lower bound on the SL probability of a gene pair from single- and double-gene perturbation responses, thereby helping distinguish some hidden SL pairs from genuine non-SL pairs. 
However, this conservative bound can be zero or nearly zero even for true SL pairs, limiting its ability to distinguish them from non-SL pairs.
We therefore propose CRP4SL (Causality-inspired Refinement and Propagation for
Synthetic Lethality). 
CRP4SL first refines BF-based scores by combining response supervision, a dual-threshold margin loss, and a regularization term.
The margin loss encourages positive scores for known SL pairs and penalizes high scores for sampled unlabeled pairs to limit their influence during propagation. 
Motivated by the fact that genes sharing SL partners tend to belong to the same compensatory pathway, CRP4SL then propagates  the refined scores over the two-hop known SL network to further distinguish hidden SL pairs from non-SL pairs that lack such compensatory relationships.  
Experiments on human cancer datasets show that CRP4SL outperforms 19 baselines
in ranking performance. A case study further shows that propagating the refined scores improves the ranks of experimentally supported but unannotated SL candidates. 
The source code and preprocessed data are available at \url{https://github.com/DMIRLAB-Group/CRP4SL}.
\end{abstract}

\begin{IEEEkeywords}
Causal inference, 
functional perturbation, 
graph learning, 
potential outcomes, 
synthetic lethality. 
\end{IEEEkeywords}

\section{Introduction}
\label{sec:introduction}

\begin{figure*}
	\centering
	\includegraphics[width=1.5\columnwidth]{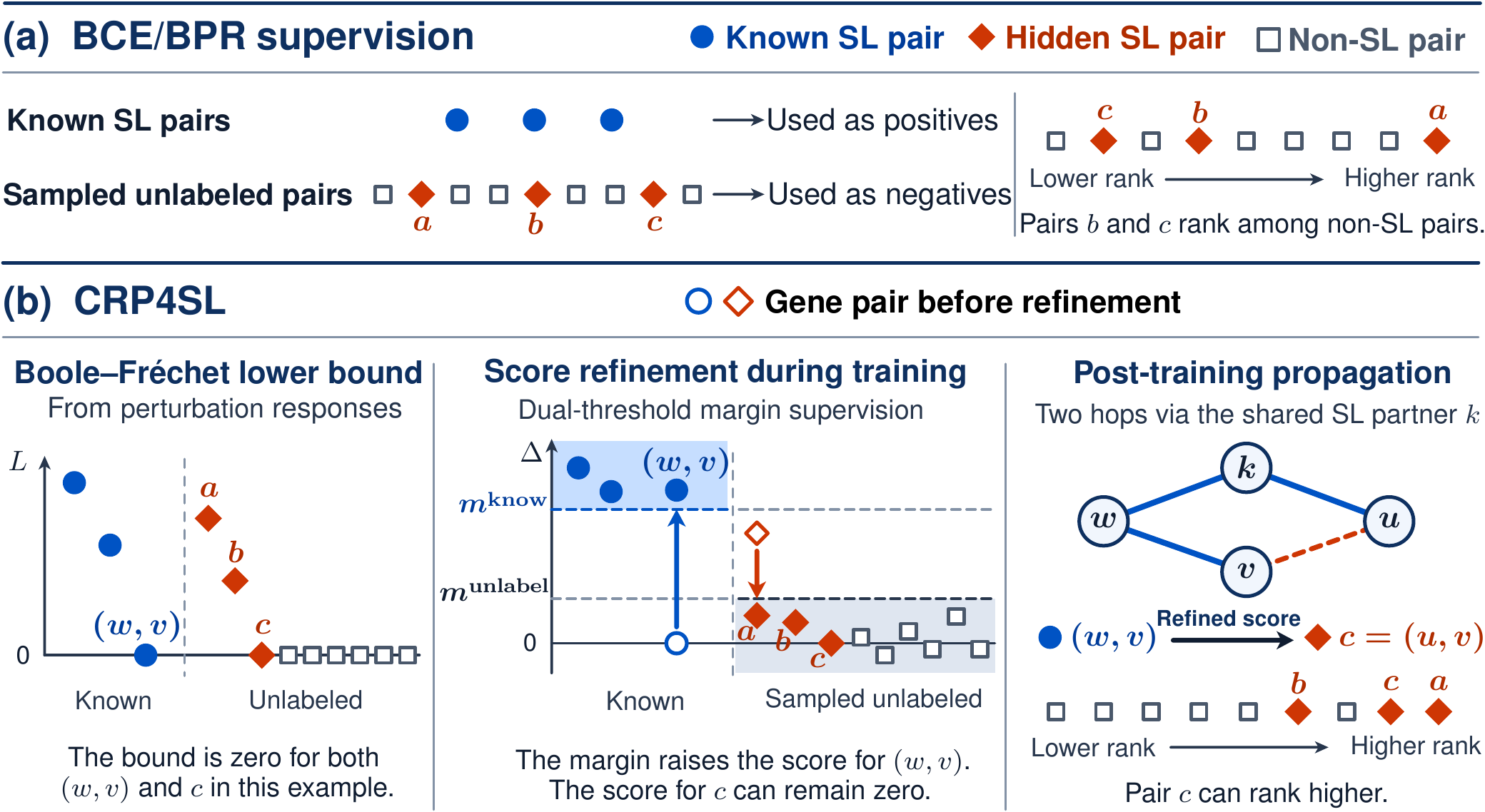}
	\caption{
Illustration of synthetic lethality (SL) prediction under incomplete annotation.
(a) BCE- and BPR-based methods treat sampled unlabeled pairs as negatives, potentially suppressing hidden SL pairs. In this example, hidden SL pairs $b$ and $c$ remain interspersed with non-SL pairs.
(b) CRP4SL first converts causal perturbation responses into Boole–Fréchet lower bounds, which already separate some hidden SL pairs but remain too conservative to distinguish the rest. Here the bound collapses to zero for both the known SL pair \((w,v)\) and the hidden SL pair \(c=(u,v)\). 
CRP4SL then raises the score of \((w,v)\) through dual-threshold margin supervision, supplying a positive ranking signal for propagation. 
Since $u$ and $w$ share a known SL partner $k$, two-hop propagation allows the refined score of $(w,v)$ to improve the rank of $c$, even when its own refined score remains zero. 
}
	\label{fig:intro}
\end{figure*}

\IEEEPARstart{S}{ynthetic} lethality (SL) arises when co-disruption of two genes is lethal, whereas disruption of either gene alone is tolerated. 
This phenomenon underpins targeted cancer therapy: inhibiting the protein products of an SL pair can selectively kill tumor cells carrying a specific genetic vulnerability, offering a rational basis for designing drug combinations. 
Experimental SL screening, however, remains costly and time-consuming, motivating computational prediction.

SL prediction is naturally cast as a ranking problem, aiming to place true SL interactions above non-SL pairs.
Existing methods mainly follow two supervision strategies.
Binary Cross-Entropy (BCE)-based methods \cite{cai2020dual,wang2021kg4sl} treat known SL pairs as positives and unlabeled pairs as negatives, fitting scores to 1 and 0.
Bayesian Personalized Ranking (BPR)-based methods \cite{wan2020exp2sl,qiang2026multi} treat known SL pairs as positive anchors and sampled unlabeled pairs as negatives, encouraging higher scores for known SL pairs.
Both approaches implicitly assume that unlabeled pairs imply low SL likelihood, imposing sustained downward pressure on all unlabeled pairs irrespective of their true status.

This assumption is too strong for SL prediction: unlabeled pairs may contain undiscovered SL interactions, and reliable non-SL labels are difficult to establish \cite{wang2022synlethdb,gokbaug2024slkb}. 
Uniform downward pressure may thus suppress hidden SL pairs rather than separate them from genuine non-SL ones. 
Even when network connectivity is exploited to learn informative gene representations \cite{cai2020dual},  the resulting scores remain subject to BCE or BPR supervision. 
As shown in Fig.~\ref{fig:intro}(a), pairs $b$ and $c$ stay entangled with non-SL pairs after such supervision. This motivates a strategy that accommodates  annotation incompleteness without requiring explicitly labeled non-SL pairs.

To this end, we propose Causality-inspired Refinement and Propagation for Synthetic Lethality (CRP4SL), a framework that exploits functional perturbation responses to separate hidden SL pairs from non-SL pairs among unlabeled candidates. 
We cast SL prediction as a causal inference problem in which gene perturbation is treated as an intervention, and use the Boole--Fr\'echet (BF) inequality to derive a valid and distribution-free lower bound on the probability that a gene pair exhibits an SL interaction from marginal single- and double-gene perturbation responses. 
As illustrated in the left panel of Fig.~\ref{fig:intro}(b), these bounds give hidden SL candidates with positive lower bounds an initial ranking advantage over genuine non-SL pairs, but cannot distinguish SL from non-SL pairs when their bounds are zero or negligibly small (e.g., known SL pair $(w,v)$ and hidden SL pair $c=(u,v)$). 
To address this remaining ambiguity, we introduce two
sequential components, namely, score refinement and SL network
propagation.
For each gene, we construct and propagate a normalized vector of BF-based scores for all pairs involving that gene. 
A zero score contributes nothing to neighborhood aggregation, even for a known SL pair. 
Meanwhile, high scores for unlabeled partners can dilute the contributions of known SL partners under this normalization. 
We therefore refine BF-based scores through dual-threshold
margin supervision, 
penalizing known SL pairs with scores
below a higher threshold and sampled unlabeled pairs with
scores above a lower threshold. 
We also use perturbation response supervision and a regularization term to guide the estimation of single- and double-gene perturbation responses.
In the middle panel of Fig.~\ref{fig:intro}(b), refinement raises the score of the known SL pair $(w,v)$, and lowers that of the sampled unlabeled pair $a$ whose initial score exceeds the lower threshold $m^{\mathrm{unlabel}}$.
The hidden SL pair $c=(u,v)$ can still have a zero score. 
Propagation then exploits functional compensation between two pathways, a common SL mechanism in which disrupting either pathway alone is tolerated but disrupting both is lethal~\cite{kelley2005systematic}.  
Genes sharing SL partners tend to lie in the same pathway branch~\cite{ye2005gene}.
In the right panel of Fig.~\ref{fig:intro}(b), $w$ and $u$ share the SL partner $k$. 
This suggests that $v$, another known SL partner of $w$, may also be synthetically lethal with $u$. 
We therefore propagate the refined score of $(w,v)$ to $c=(u,v)$, allowing $c$ to rank higher even when its direct score is zero. 
Our contributions are as follows:
\begin{enumerate}
\item We describe the SL event from a causal perspective and derive a probabilistic lower bound from marginal perturbation responses, laying the groundwork for causality-inspired SL prediction.
\item We propose CRP4SL, which integrates score refinement and SL network propagation to prioritize hidden SL pairs without requiring explicit non-SL labels.
\item We show that CRP4SL outperforms 19 baselines on all four ranking metrics and demonstrate its practical utility in a case study under missing perturbation responses.
\end{enumerate}

\section{Related Work}
\subsection{SL Prediction without Functional Perturbation Responses}
Existing SL prediction methods that primarily rely on known SL labels fall into three broad categories. 
Matrix factorization methods such as SL$^2$MF~\cite{DBLP:journals/tcbb/LiuWLLZ20} and GRSMF~\cite{DBLP:journals/bmcbi/HuangWLOZ19} learn low-dimensional representations of the SL interaction matrix using
logistic matrix factorization and graph regularization, respectively. 
Graph neural network (GNN)-based methods exploit the topology of known SL networks to learn gene embeddings \cite{chen2025interpretable}, including DDGCN~\cite{cai2020dual} with dual dropout and NSF4SL~\cite{wang2022nsf4sl} with contrastive learning. Multi-source fusion methods incorporate complementary biological information, such as MSITN~\cite{qiang2026multi} integrating knowledge graphs through multi-semantic message passing and MuSL~\cite{feng2026musl} combining transcriptomics, protein sequences, and protein-protein interaction networks.

Many of the above methods adopt BCE or BPR as their training objectives.
Even for those that employ GNNs for information propagation, representation learning is still guided by these objectives~\cite{cai2020dual,qiang2026multi}. 
In contrast, CRP4SL performs propagation without a separate optimization objective. 
It propagates refined BF-based scores through shared SL
partners, allowing candidates with low or zero direct scores to receive ranking signals from other gene pairs.

\subsection{SL Prediction Based on Functional Perturbation Responses}
Functional perturbation data provide direct functional evidence for SL prediction. 
Existing methods mainly follow three directions. 
The first line analyzes single-gene dependencies through statistical inference or response learning. 
SLIdR~\cite{srivatsa2022discovery} and SLAYER~\cite{cohen2025slayer} identify potential SL interactions by analyzing associations between gene dependencies and cancer genomic alterations. 
PARIS~\cite{benfatto2021uncovering} and RFM~\cite{cai2023synthetic} infer SL partners by predicting single-gene knockout responses and analyzing feature importance. 
The second line integrates gene dependencies with other biological data. ELISL~\cite{tepeli2024elisl} integrates CRISPR dependency features with multi-omics data, while MVGCN-iSL~\cite{fan2023multi} and MLEC-iSL~\cite{fan2024synthetic} combine gene essentiality and biological networks through graph representation learning. 
The third line infers genetic interactions from combinatorial perturbations. 
GEMINI~\cite{zamanighomi2019gemini} jointly estimates single- and double-gene perturbation effects using a variational Bayesian model, 
while Thompson et al.~\cite{thompson2021combinatorial} identify genetic interactions by comparing observed double-perturbation effects with the expected double-perturbation effects under Bliss independence~\cite{bliss1939toxicity}.

Despite these advances, effectively prioritizing hidden SL pairs over non-SL pairs  remains challenging.
Some methods use BCE or BPR objectives that treat unlabeled pairs as negatives, while others rely on statistical associations or heuristic scores with limited theoretical support for ranking candidate pairs. 
In contrast, we derive a BF lower bound from marginal perturbation responses and theoretically characterize when it can distinguish hidden SL pairs from non-SL pairs and when it cannot. 
Guided by this analysis, we designed CRP4SL to address the remaining ambiguity through score refinement and propagation over the known SL network, with the latter being inspired by a common biological mechanism underlying SL.

\section{Notation and Problem Formulation}
\label{sec:problem}
Throughout this paper, calligraphic letters denote sets, bold uppercase letters denote matrices, bold lowercase letters denote vectors, and italic lowercase letters denote scalars. Randomness is specified when introduced. Otherwise, quantities are treated as fixed. Here, $L_{uv}$ denotes the scalar Boole--Fr\'echet lower bound for the gene pair $(u,v)$.

Let $\mathcal{V}=\{1,\dots,n^{\mathcal{V}}\}$ be the set of genes.  
Known SL interactions are encoded by an adjacency matrix $\mathbf{A}\in \{0,1\}^{|\mathcal{V}|\times |\mathcal{V}|}$, where $A_{uv}$$=$$1$ indicates a known SL pair $(u, v)$. 
Let $\mathcal{C} = \{1,\dots,n^{\mathcal C}\}$ denote the set of experimental context identifiers. 
We further denote by $\mathcal{D}^{\mathrm{resp}}$ the functional perturbation response dataset, containing empirical perturbation responses $y_{uv,a}^{c}\in[0,1]$ for the gene pair $(u,v)$ under a perturbation pattern $a\in \{10,01,11\}$ in the experimental context $c\in\mathcal{C}$. 
Here, $a$$=$$10$, $a$$=$$01$, and $a$$=$$11$ denote perturbing gene $u$ alone, gene $v$ alone, and both genes simultaneously, respectively. 
The context index $c$ identifies the experimental setting, such as a specific cell line or study-specific assay condition.

Given the gene features, known SL interactions, 
and perturbation response data, 
our goal is to learn a scoring function $f_{\Theta}(u,v)\in\mathbb{R}$ that ranks candidate gene pairs in descending order, 
aiming to surface undiscovered SL interactions. 
Note that our goal does not require an SL interaction to be consistent across different contexts. 
A gene pair is considered SL if it exhibits SL in at least one experimental context.

\section{Causal Formulation and Motivation of Our Approach}
\subsection{Partial Identification of the SL Probability}
\label{subsec:causal_partial_identification}

To define a cell's potential outcomes within each experimental context in terms of its own perturbation pattern alone, we adopt the stable unit treatment value assumption (SUTVA)~\cite{vanderweele2013causal}, which requires that a cell's potential outcome under a given perturbation be unaffected by perturbations applied to other cells and that each gene perturbation be well defined. 
Perturbation responses are taken from controlled CRISPR screens with predefined single- and dual-gene perturbations~\cite{horlbeck2018mapping}.
Fitness estimates in such screens predominantly reflect the cell-autonomous effects of gene perturbation~\cite{eirew2022accurate}, lending support to the no-interference assumption.

\begin{figure}
  \centering
  \includegraphics[width=0.35\columnwidth]{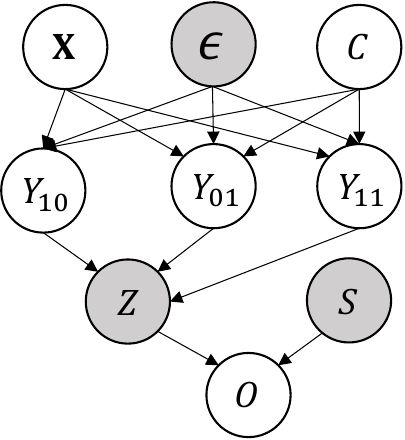}
  \caption{Causal diagram of synthetic lethality. 
Gene-pair features $\mathbf{X}$, experimental context $C$, and shared cell-level factors $\epsilon$ determine the potential outcomes $Y_{10},Y_{01},Y_{11}$, which jointly define the latent SL event $Z$.
The potential outcomes under different interventions cannot be jointly observed on the same cell, so $Z$ is not directly observable. 
The arrow $Z$$\to$$O$ summarizes the relationship between cell-level SL events and the recorded gene-pair label $O$ under an incomplete annotation mechanism $S$. 
Gray nodes denote unobserved variables.
}
  \label{fig:causal_graph}
\end{figure}

For a gene pair $(u,v)$, let $\mathbf{X}$ and $C$ denote the random variables for its biological features and experimental context, with $C\in\mathcal{C}$.  
Consider a cell randomly sampled conditional on $\mathbf{X}=\mathbf{x}_{uv}$ and $C=c$. 
Let $Y_{uv,11}^{c},Y_{uv,10}^{c},Y_{uv,01}^{c}\in\{0,1\}$ denote the binary potential outcomes under the double-gene  and two single-gene perturbations, where $Y^c_{uv, a}=11$ indicates cell death and 0 survival. 
As illustrated in Fig.~\ref{fig:causal_graph}, these potential outcomes can be written as $Y_{uv,a}^{c}=f_Y(\mathbf{x}_{uv},c,a,\epsilon)$ for $a\in\{10,01,11\}$. 
Here, $\epsilon$ represents unobserved cell-level factors, such as cell-cycle phase and metabolic state before  perturbation, that may vary across cells but are shared by all three potential outcomes of a given cell. 

From a causal perspective, SL is a joint event in which the double-gene perturbation causes cell death, whereas neither single-gene perturbation causes cell death.  
We formalize this event as follows. 
\begin{definition}[Synthetic Lethality Event]
For a gene pair $(u,v)$ under experimental context $C=c$, the SL event is
\begin{equation}
Z_{uv}^{c}
=
\mathbb{I}\left(
Y_{uv,11}^{c}=1
\land
Y_{uv,10}^{c}=0
\land
Y_{uv,01}^{c}=0
\right),
\label{eq:sl_event}
\end{equation}
where $\mathbb{I}(\cdot)$ is the indicator function.
\end{definition}
Accordingly, the SL-event probability is 
\begin{equation}
\begin{aligned}
&p^{c, \mathrm{SL}}(u,v)
=P(Z_{uv}^{c}=1\mid \mathbf{X}=\mathbf{x}_{uv},C=c)\\
&=P(Y_{uv,11}^{c}=1,
Y_{uv,10}^{c}=0,
Y_{uv,01}^{c}=0
\mid \mathbf{X}=\mathbf{x}_{uv},C=c).
\end{aligned}
\label{eq:sl_prob}
\end{equation}

Let $p_a^{c}(u,v)=P(Y_{uv,a}^{c}=1\mid \mathbf{X}=\mathbf{x}_{uv},C=c)$ denote the marginal cell death probability under the perturbation pattern $a$. 
The shared $\epsilon$ in Fig.~\ref{fig:causal_graph} allows the three potential outcomes to remain dependent even after conditioning on $\mathbf{X}$ and $C$. 
Since each cell receives only one perturbation pattern, its three potential outcomes are never jointly observed and $Z_{uv}^{c}$ remains latent. 
Without further assumptions on their dependence, 
 $p^{c,\mathrm{SL}}(u,v)$ is generally not point identified from the marginals alone. 
For any joint distribution consistent with these marginals, the Boole--Fr\'echet (BF) inequalities yield the distribution-free lower bound 
\begin{equation}
p^{c,\mathrm{SL}}(u,v)
\geq
L_{uv}^c
=
\max\left(
p_{11}^{c}(u,v)-p_{10}^{c}(u,v)-p_{01}^{c}(u,v),
0
\right).
\label{eq:fb_lower_bound}
\end{equation}

Since SL prediction typically aims to determine whether a gene pair exhibits SL in at least one context, we aggregate context-specific bounds by taking their maximum,
\begin{equation}
L_{uv} :=\max_{c\in\mathcal{C}}L_{uv}^c, \quad L_{uv}\leq\max_{c\in\mathcal{C}}p^{c, \mathrm{SL}}(u,v). 
\label{eq:max_lower_bound}
\end{equation}
Thus, $L_{uv}$ provides a lower bound on the maximum probability of an SL event across the considered experimental contexts.

\subsection{Incomplete Annotation and Ranking Implications of the BF Lower Bound}
\label{subsec:properties}
In Fig.~\ref{fig:causal_graph}, $S$ represents the incomplete annotation process that produces the gene-pair label $O$. 
We take $O=1$ as evidence that the pair exhibits SL in at least one context. 
Because screening and curation are incomplete, $O=0$ leaves the pair's SL status unresolved. 
Despite this one-sided annotation, many existing SL prediction methods treat unlabeled pairs as negative examples or as sampled ranking negatives~\cite{cai2020dual,wang2021kg4sl,wan2020exp2sl,qiang2026multi}, implicitly assuming that unrecorded pairs are non-SL or less likely to be SL than known positives.
As a result, hidden SL pairs may be ranked lower simply because they remain unannotated.

We next characterize what the BF bound can and cannot certify.
\begin{proposition}[Partial Identification of the SL Event]
\label{prop:partial_id}
For any gene pair $(u,v)$, the aggregated BF bounds bracket the maximum SL-event probability as
\begin{equation}
L_{uv}\;\leq\;\max_{c\in\mathcal{C}}p^{c,\mathrm{SL}}(u,v)\;\leq\;U_{uv},
\label{eq:bracket}
\end{equation}
where $L_{uv}=\max_{c}\max\left(p_{11}^{c}-p_{10}^{c}-p_{01}^{c},0\right)$ and $U_{uv}=\max_{c}\min\left(p_{11}^{c},\,1-p_{10}^{c},\,1-p_{01}^{c}\right)$.
Consequently, $L_{uv}>0$ certifies a positive SL event probability in at least one context, whereas $U_{uv}=0$ certifies its absence in every context.
\end{proposition}

The upper bound rules out SL in all contexts only when $U_{uv}=0$.
Genuine non-SL pairs necessarily have $L_{uv}=0$, so hidden SL pairs with positive lower bounds rank above them. 
However, $L_{uv}^{c}>0$ requires $p_{11}^{c}>p_{10}^{c}+p_{01}^{c}$.
To illustrate how restrictive this condition is, we compare it with the criterion for synergy under Bliss independence~\cite{bliss1939toxicity}.
Under this criterion, any double-gene response above the Bliss baseline $p_{10}^{c}+p_{01}^{c}-p_{10}^{c}p_{01}^{c}$ indicates synergy, whereas a positive BF bound requires the response $p^c_{11}$ to exceed the above Bliss  baseline by more than $p_{10}^{c}p_{01}^{c}$.
A true SL pair can therefore have a zero BF bound in every context even if its double-gene response exceeds the Bliss baseline in some contexts.

To alleviate this remaining ambiguity, we adopt a sequential procedure, namely,  refinement and SL network propagation. 
First, the BF lower bound can be zero even for a known SL pair, in which case it would contribute nothing to neighborhood aggregation if used directly.
We therefore use a higher threshold to encourage positive scores for known SL pairs.
For each gene, we construct a normalized vector of BF-based scores for all pairs involving that gene before propagation. 
Excessively high scores for unlabeled partners can thus dilute the contributions of known SL pairs, which provide reliable propagation information.
To mitigate this effect, we use a lower positive threshold to penalize sampled unlabeled pairs only when their scores exceed it.
This lower threshold does not cap the propagated scores, allowing hidden SL pairs to attain higher ranks through propagation. 
Second, a common SL mechanism involves functional compensation between two biological pathways~\cite{kelley2005systematic}, and genes sharing SL partners tend to lie in the same pathway branch~\cite{ye2005gene}.
We therefore propagate the refined scores along two-hop paths in the known SL network.
This can improve the ranks of hidden SL pairs with low or zero direct scores. 
Further details are provided in the next section.

\section{Methods}

\begin{figure*}
	\centering
	\includegraphics[width=0.78\textwidth]{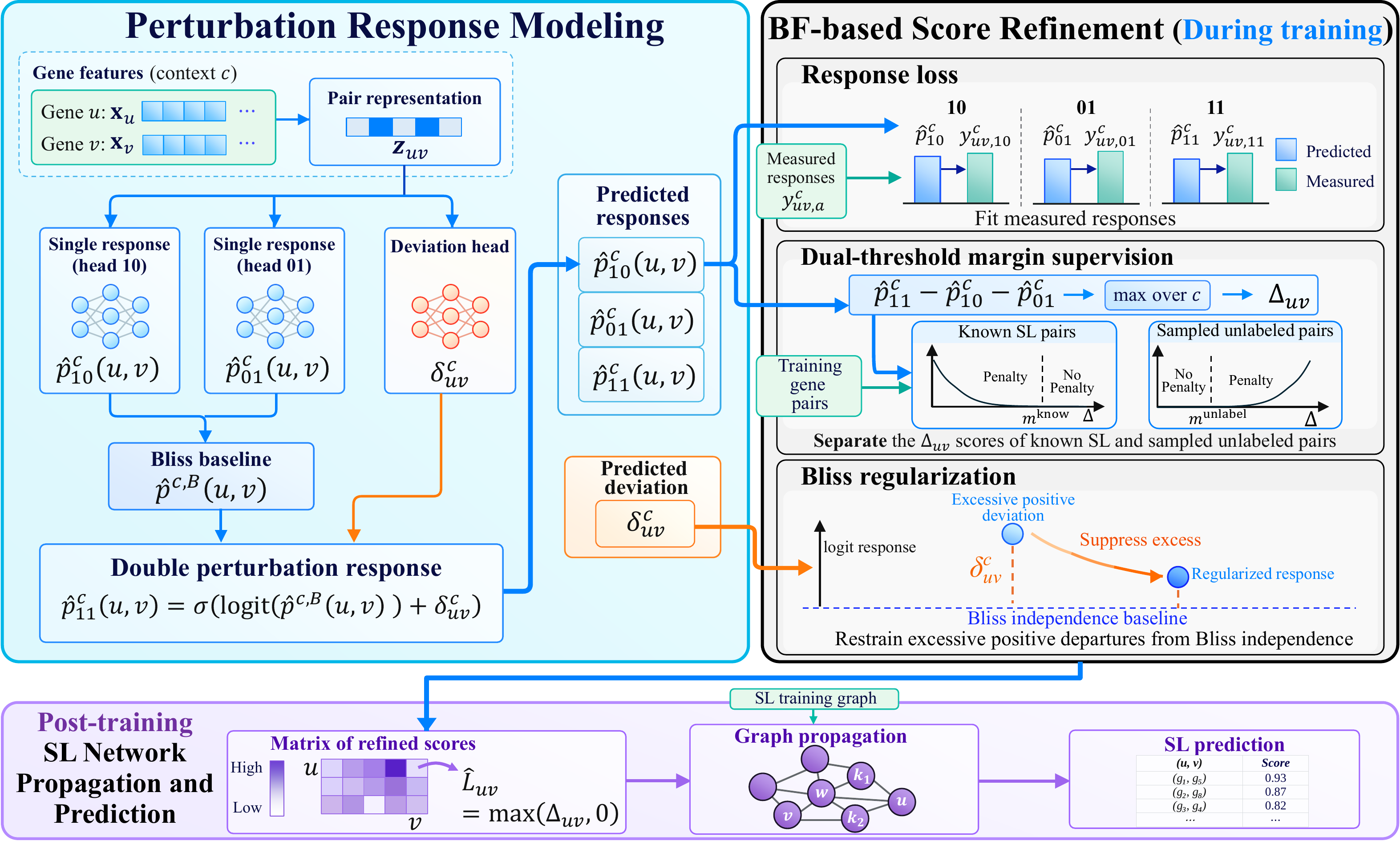}
	\caption{
CRP4SL takes gene features, experimental context, and the known SL network as inputs and produces a ranked list of candidate SL pairs. 
(Left) The response model predicts the two single-gene responses and a deviation from the Bliss independence baseline, from which the double-gene response is derived. 
(Right) During training, CRP4SL jointly optimizes the response loss, the dual-threshold margin loss applied to the signed BF difference $\Delta_{uv}$, and a one-sided Bliss penalty.
(Bottom) After training, it builds a row-normalized matrix from the refined scores and propagates each row as a gene-specific score vector over the known SL network.
}
	\label{fig:framework}
\end{figure*}

Following the two complementary strategies outlined in the preceding section, we present CRP4SL (Causality-inspired Refinement and Propagation for Synthetic Lethality). 
During training, CRP4SL jointly models perturbation responses and refines the resulting BF-based scores. 
After training, it propagates the refined scores over the known SL network.
Fig.~\ref{fig:framework} illustrates the overall architecture.

\subsection{Perturbation Response Modeling}
\label{subsec:response_model}

For a gene pair $(u,v)$ in context $c$, we build a context-aware representation to predict its perturbation responses.
Let $\mathbf{e}_u$ and $\mathbf{g}_u$ denote the trainable embedding and biological features of gene $u$, with integrated representation $\mathbf{h}_u=\mathbf{e}_u+\mathbf{W}_x\mathbf{g}_u$, where $\mathbf{W}_x$ projects $\mathbf{g}_u$ into the embedding space.
A pair is represented by concatenating the two gene representations with their element-wise product and absolute difference, then passing the result through a two-layer MLP: 
\begin{equation}
\mathbf{z}_{uv}=
\operatorname{MLP}\left(
[\mathbf{h}_u\Vert\mathbf{h}_v\Vert
(\mathbf{h}_u\odot\mathbf{h}_v)\Vert
|\mathbf{h}_u-\mathbf{h}_v|]
\right).
\end{equation}

To capture context dependence, we introduce a learnable embedding $\mathbf e_c$ per context and three prediction heads $j\in\{10,01,\delta\}$ for the two single-gene responses and the logit-scale deviation of the double-gene response from the Bliss independence baseline.
The output of the head $j$ is
\begin{equation}
\label{eq:head_logit}
r_{uv,j}^{c}
=
\mathbf{w}_j^\top\mathbf{z}_{uv}
+\mathbf{v}_j^\top(\mathbf{h}_u\odot\mathbf{h}_v)
+(\mathbf{M}_j\mathbf{z}_{uv})^\top\mathbf{e}_c
+b_j,
\end{equation}
where the four terms capture the pair representation, pairwise interaction, context modulation, and bias. 
The single-gene heads map $r_{uv,10}^{c}$ and $r_{uv,01}^{c}$ through the sigmoid function to predict marginal cell death probabilities,
$\hat{p}_{10}^{c}(u,v)=\sigma(r_{uv,10}^{c})$ and $\hat{p}_{01}^{c}(u,v)=\sigma(r_{uv,01}^{c})$.

Under Bliss independence~\cite{bliss1939toxicity}, the joint survival probability under double perturbation is the product of the two single-gene survival probabilities. 
The corresponding baseline for the probability of cell death under double perturbation is
\begin{equation}
\hat p^{c,B}(u,v)
=
1-\big(1-\hat p_{10}^{c}(u,v)\big)
\big(1-\hat p_{01}^{c}(u,v)\big).
\end{equation}
Rather than predicting the double-gene response independently, we model it as a logit-space deviation from this baseline,
\begin{equation}
\hat p_{11}^{c}(u,v)
=
\sigma\left(
\operatorname{logit}\big(\hat p^{c,B}(u,v)\big)
+\delta_{uv}^{c}
\right), 
\delta_{uv}^{c}=r_{uv,\delta}^{c},
\end{equation}
so that $\delta_{uv}^{c}=0$ recovers the Bliss baseline.

Predicted responses are fitted with weighted loss 
\begin{equation}
\mathcal{L}^{\mathrm{response}}
=
\sum_{(u,v,c,a)\in\mathcal{D}^{\mathrm{resp}}}
\omega_{uv,a}^{c}
\operatorname{BCE}
\left(
\hat p_a^c(u,v), y_{uv,a}^{c}
\right),
\end{equation}
where $\omega_{uv,a}^{c}$ is the weight of the corresponding observation.
We divide the total weight equally among perturbation patterns, then among studies within each pattern and among contexts within each study.
Within each resulting group, observation weights are proportional to the square root of the number of measurements~\cite{rajamani2021dynamic}.

\subsection{BF-based Score Refinement}
\label{subsec:margin_bliss}

To refine scores for propagation, we apply a dual-threshold margin loss directly to the signed difference $\Delta_{uv}$ during training.  
Following \eqref{eq:fb_lower_bound}--\eqref{eq:max_lower_bound}, we compute this difference from the predicted responses, omitting only the truncation at zero. 
\begin{equation}
\Delta_{uv}^{c}
=
\hat p_{11}^{c}(u,v)
-\hat p_{10}^{c}(u,v)
-\hat p_{01}^{c}(u,v),
\quad
\Delta_{uv}=\max_{c\in\mathcal C}\Delta_{uv}^{c}.
\label{eq:signed_fb}
\end{equation}
Unlike $L_{uv}$ in \eqref{eq:max_lower_bound},
$\Delta_{uv}$ retains negative values, allowing the margin
loss to provide gradients even for known SL pairs with
$\Delta_{uv}<0$.

Let $\mathcal{P}$ and $\mathcal{U}$ denote the known SL and sampled unlabeled pairs in the training set.
The margin loss is
\begin{equation}
\begin{aligned}
\mathcal L^{\mathrm{margin}}
=
&\frac{1}{|\mathcal{P}|}\sum_{(u,v)\in\mathcal{P}}
\left[
\frac{\max(m^{\mathrm{know}}-\Delta_{uv}, 0)}{\tau}
\right]^2\\
&+
\frac{1}{|\mathcal U|}
\sum_{(u,v)\in\mathcal U}
\left[
\frac{\max(\Delta_{uv}-m^{\mathrm{unlabel}}, 0)}{\tau}
\right]^2,
\end{aligned}
\end{equation}
where $m^{\mathrm{know}} > m^{\mathrm{unlabel}} > 0$ and $\tau$ controls the loss scale.
The first term encourages an increase in $\Delta_{uv}$ for known SL pairs with $\Delta_{uv}  < m^{\mathrm{know}}$, 
helping them contribute more to neighborhood aggregation. 
As described in the next subsection, we jointly normalize the scores of all pairs involving a given gene before using them in neighborhood aggregation. 
High scores for unlabeled pairs can thus dilute the contributions of known SL pairs. 
To mitigate this effect, the second term penalizes sampled unlabeled pairs only when $\Delta_{uv} > m^{\mathrm{unlabel}}$, leaving small positive values unpenalized. 
Once a pair satisfies its margin, its own margin term contributes no gradient, although joint training can still change its score.

To discourage excessive positive deviations of the predicted double-gene response from the Bliss baseline in logit space, we add a one-sided penalty,
\begin{equation}
\mathcal L^{\mathrm{Bliss}}
=
\frac{1}{|\mathcal Q|}
\sum_{(u,v)\in\mathcal Q}
\left(
\max_{c\in\mathcal C}\max(\delta_{uv}^{c}, 0)
\right)^2,
\end{equation}
where $\mathcal Q$ is a uniformly sampled set of gene pairs. 
This term leaves nonpositive deviations unpenalized because they cannot inflate the BF  scores used for propagation. 
Specifically, $\delta_{uv}^{c}\leq 0$ implies $\Delta_{uv}^{c}\leq 0$, yielding $\max(\Delta_{uv}^{c},0)=0$ in that context.

The overall objective is
\begin{equation}
\mathcal L
=
\mathcal L^{\mathrm{response}}
+
\lambda^{\mathrm{margin}}\mathcal L^{\mathrm{margin}}
+
\lambda^{\mathrm{Bliss}}\mathcal L^{\mathrm{Bliss}}, 
\label{eq:total_loss}
\end{equation}
where $\lambda^{\mathrm{margin}}$ and $\lambda^{\mathrm{Bliss}}$ control the contributions of the two regularization objectives.

\subsection{SL Network Propagation}
\label{subsec:graph_propagation}
After training, we compute the refined scores $\hat L_{uv}=\max(\Delta_{uv},0)$ and propagate them over the training SL network to rank unlabeled gene pairs.
Although $\hat L_{uv}$ shares the form of $L_{uv}$ in \eqref{eq:max_lower_bound}, it is computed from predicted perturbation responses and serves as a ranking signal rather than a probability estimate.

Let $\hat{\mathbf L}=(\hat L_{uv})$ denote the refined score matrix. 
We derive a symmetric score matrix from $\hat{\mathbf L}$ and normalize each nonzero row to sum to one, leaving zero rows unchanged.
We denote the resulting matrix by $\hat{\mathbf L}^{\mathrm{norm}}$, where each row represents a gene-specific score vector for propagation. 
We then apply a two-hop topological operator
\begin{equation}
\mathbf T = \mathbf A \mathbf D^{-1} \mathbf A,
\qquad
\mathbf R = \mathbf T \hat{\mathbf L}^{\mathrm{norm}},
\label{eq:propagate}
\end{equation}
where $\mathbf D$ is the degree matrix of $\mathbf A$. 
Let $\mathcal N(k)$ denote the set of known SL partners of gene $k$ in the training network, and let $d_k=|\mathcal N(k)|$. 
In the bottom of Fig.~\ref{fig:framework}, genes $w$ and $u$ share two known SL partners, $k_1$ and $k_2$, suggesting that they may lie in the same pathway branch~\cite{ye2005gene}.
Since $v$ is a known SL partner of $w$, it may also be an SL partner of $u$.
We therefore propagate the normalized score of $(w,v)$ to the candidate pair $(u,v)$. 
Specifically, $R_{uv}=\sum_w T_{uw}\hat L^{\mathrm{norm}}_{wv}$ aggregates the normalized scores of pairs $(w,v)$,  where $T_{uw}=\sum_{k\in\mathcal N(u)\cap\mathcal N(w)}1/d_k$
weights each shared SL partner by the inverse of its degree. 
In this example, the two paths through $k_1$ and $k_2$
together contribute
$(1/d_{k_1}+1/d_{k_2})\hat L^{\mathrm{norm}}_{wv}$
to $R_{uv}$.
This contribution is positive whenever
$\hat L^{\mathrm{norm}}_{wv}>0$, even if $\hat L_{uv}=0$.

Symmetrizing $\mathbf R$ and applying a logarithmic transform give the final ranking score
\begin{equation}
\label{eq:final_score}
\hat s_{uv}=\log\left(1+\frac{R_{uv}+R_{vu}}{2}\right).
\end{equation}

\section{Experiments}
\subsection{Experimental Setup}
\subsubsection{Datasets and baselines}
To evaluate the effectiveness of CRP4SL, we adopted the benchmark dataset provided by the Synthetic Lethality Benchmark (SLBenchmark) ~\cite{feng2023benchmarking}. 
The dataset was collected from SynLethDB 2.0 \cite{wang2022synlethdb}, a comprehensive database of synthetic lethal interactions, and contains 35,913 human SL gene pairs involving 9,845 genes. 
We followed the CV1 protocol of SLBenchmark and generated five folds with random seed 123.

For the response branch, we compiled single- and double-gene perturbation measurements from published combinatorial CRISPR screens~\cite{horlbeck2018mapping,harle2025compendium} and SLKB~\cite{gokbaug2024slkb}. 
After mapping to the benchmark genes, the response pool contains 21,899 pair-context records covering 7,970 distinct gene pairs and 1,190 genes from 12 studies.
We treat each distinct combination of study, cell line, and
available assay conditions as a separate experimental context, yielding 76 contexts, each represented by a learnable embedding. 
Measured growth or depletion readouts, primarily at the gRNA construct level across experimental replicates, are converted to response targets in $[0,1]$ by computing the fraction of readouts at or below $-0.5$, 
a cutoff previously used for scaled log-fold changes
in CRISPR screens~\cite{merk2024crispr}. 
Response supervision uses the same cross-validation splits as SL evaluation, excluding records associated with validation or test pairs from the training set.

We compared CRP4SL with 19 representative baseline methods, divided into two categories according to their primary data sources and methodologies.

The first category relies primarily on known SL interactions and includes three types of methods. Matrix factorization methods include SL$^2$MF~\cite{DBLP:journals/tcbb/LiuWLLZ20}, which uses logistic matrix factorization with importance weighting, and CMFW~\cite{DBLP:journals/bioinformatics/LianyJR20}, which jointly factorizes heterogeneous data matrices. 
Among graph-based methods, DDGCN~\cite{cai2020dual} combines
graph convolution with node and edge dropout, while
GCATSL~\cite{DBLP:journals/bioinformatics/LongWLZKLL21}
employs contextual attention. 
SLMGAE~\cite{DBLP:journals/titb/HaoWFWCL21} uses multi-view graph learning, while
MGE4SL~\cite{lai2021predicting} uses a network ensemble.
KG4SL~\cite{wang2021kg4sl} and KG-SLomics~\cite{lee2025kg} use knowledge graphs, with
the latter also incorporating multi-omics data.
NSF4SL~\cite{wang2022nsf4sl}, SLGRN~\cite{jiang2025graph}, and
GiGCN~\cite{wang2026gigcn} explore contrastive learning, graph representation learning,
and signed genetic interactions, respectively.
Multi-source fusion methods include MSITN~\cite{qiang2026multi}, which integrates heterogeneous biological relations, and MuSL~\cite{feng2026musl}, which combines transcriptomic, protein sequence, and protein interaction data. 
DGIB4SL~\cite{chen2025interpretable} is excluded from our full-catalog comparison because its inference involves extracting an enclosing KG subgraph and generating three subgraphs per candidate gene pair, making full-catalog inference computationally prohibitive.

The second category exploits perturbation-derived features for SL prediction.
EXP2SL~\cite{wan2020exp2sl} uses shRNA perturbation-induced gene expression profiles as gene features and combines the encoded representations of two genes to predict cell-line-specific SL interactions through semi-supervised learning, 
while SBSL~\cite{seale2022overcoming} combines CRISPR- and RNAi-derived gene dependency scores with mutation data to construct pairwise features.
MVGCN-iSL~\cite{fan2023multi} uses CRISPR essentiality scores to construct a co-essentiality network and node features.
SLWise~\cite{pu2023using} constructs biological graphs from perturbation-induced expression profiles and gene effect scores, while MLEC-iSL~\cite{fan2024synthetic} incorporates CRISPR essentiality scores into gene representations.
ELISL~\cite{tepeli2024elisl} derives gene dependency features conditioned on mutation or expression status and integrates them with other biological features through forest ensembles.

\subsubsection{Implementation details}
Following SLBenchmark~\cite{feng2023benchmarking}, we randomly sample unlabeled pairs at a 1:1 ratio to known SL pairs. 
For the ranking task, each query gene is evaluated against the full gene catalog, excluding self-pairs and gene pairs used for training or validation. 
We use two ranking metrics, Normalized Discounted Cumulative Gain (NDCG@K) and Recall@K, and two classification metrics, F1 and accuracy (ACC). 
NDCG@K evaluates whether known SL partners are ranked near the top of the predicted list, whereas Recall@K measures the proportion of known SL partners retrieved among the top-$K$ predictions.
For F1 and ACC, the classification threshold is selected by maximizing F1 on the validation set and then fixed for evaluation on the corresponding test set. 
We report NDCG@K and Recall@K at $K=10$ and $K=50$. 
We tune hyperparameters and select the final model based on the highest validation NDCG@10.

For CRP4SL, we optimized the model using Adam. 
The response predictor uses 256-dimensional gene embeddings, 64-dimensional hidden layers, and 16-dimensional context embeddings. 
We train CRP4SL in two stages, jointly optimizing  
the response loss, margin loss, and one-sided Bliss penalty in both. 
We first trained for 200 warm-up epochs at a learning rate of 0.01.
Starting from the model parameters that yielded the lowest
training loss during warm-up, we then trained for another 100 epochs at a learning rate of 0.0003. 
We set the Bliss penalty weight $\lambda^{\mathrm{Bliss}}$ to 10 and the margin loss
weight $\lambda^{\mathrm{margin}}$ to 0.5. 
The thresholds for known SL pairs $m^{\mathrm{know}}$ and sampled unlabeled pairs $m^{\mathrm{unlabel}}$ are 0.30 and 0.10, respectively. 
We set the scale factor $\tau$ to 0.05.

Our baseline implementations and hyperparameter settings follow the original publications and available code.
We evaluated all methods on SLBenchmark using the same data splits and evaluation protocol.

\subsection{Conservativeness of the BF Lower Bound}
\label{subsec:empirical_responses}

\begin{figure}
    \centering
    \includegraphics[width=\columnwidth]{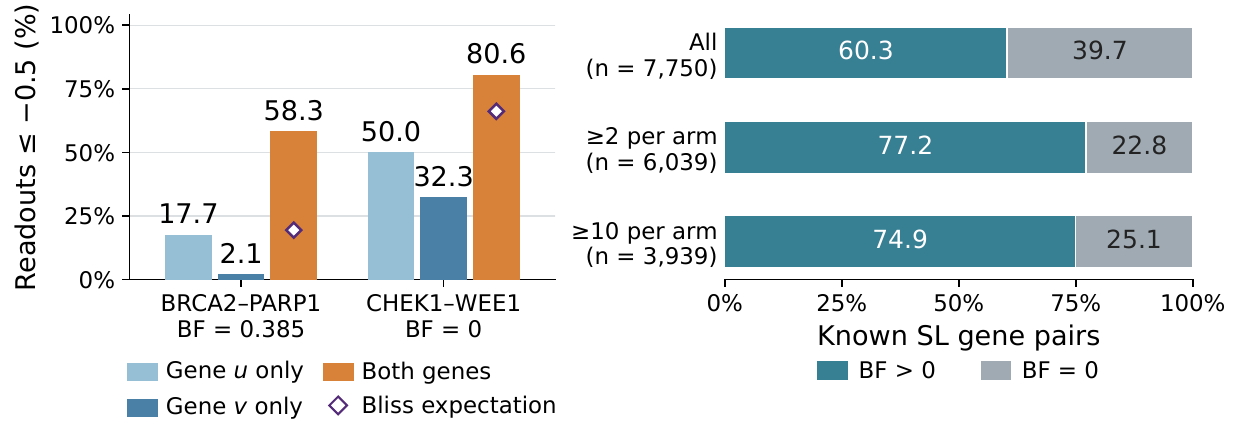}
    \caption{Empirical analysis of the conservativeness of the BF lower bound. 
    Left: single- and double-gene perturbation responses of two known SL pairs
in the HT29 cell line, with their corresponding Bliss expectations. 
Right: proportions of known SL pairs with positive and zero empirical BF
scores for different minimum numbers of measurements per perturbation pattern.}
    \label{fig:measured_responses}
\end{figure}

To quantify the proportion of known SL pairs with zero empirical BF scores, we analyze 15,959 pair covering 7,750 known SL pairs, each with measurements for all three perturbation patterns in a given experimental context. 
For each pair, we compute the empirical BF-based score directly from the measured responses in each context and take the maximum across contexts.

Fig.~\ref{fig:measured_responses}(left) illustrates the measured
perturbation responses of two known SL pairs in the HT29 cell line.
BRCA2--PARP1 exhibits a positive empirical BF score, whereas
CHEK1--WEE1 receives a zero score despite its double-gene response
exceeding the Bliss expectation.
Across the 7,750 known SL pairs, 39.7\% have zero empirical BF scores
in all measured contexts.
This proportion remains at 22.8\% and 25.1\% when requiring at least
two and ten readouts per perturbation pattern within each context,
respectively (Fig.~\ref{fig:measured_responses}(right)).
These observations illustrate that the BF lower bound responds
to pronounced synergy but can remain zero under moderate compensation, 
 motivating our score refinement and propagation.

\subsection{Comparison with Baselines}

\begin{table*}[t]
\centering
\caption{Performance comparison of the SL prediction methods
(mean $\pm$ standard deviation over five folds).
The best and second-best mean values are shown in
bold and underlined, respectively.}
\label{tab:performance_comparison}
\footnotesize
\setlength{\tabcolsep}{4pt}
\renewcommand{\arraystretch}{1.10}
\begin{tabular}{lcccccc}
\toprule
Method (Year) & NDCG@10 (\%) & NDCG@50 (\%) & Recall@10 (\%) & Recall@50 (\%) & F1 (\%) & ACC (\%) \\
\midrule
SL$^2$MF (2020) & 22.73 $\pm$ 0.71 & 26.92 $\pm$ 0.69 & 25.12 $\pm$ 0.84 & 32.18 $\pm$ 0.71 & 75.13 $\pm$ 0.63 & 78.21 $\pm$ 0.46 \\
CMFW (2020) & 21.34 $\pm$ 1.56 & 24.68 $\pm$ 1.11 & 29.75 $\pm$ 2.11 & 41.09 $\pm$ 0.50 & 84.22 $\pm$ 0.47 & 84.81 $\pm$ 0.46 \\
\midrule
DDGCN (2020) & 22.90 $\pm$ 0.66 & 25.83 $\pm$ 1.69 & 32.91 $\pm$ 1.08 & 42.48 $\pm$ 3.18 & 77.76 $\pm$ 6.22 & 75.82 $\pm$ 14.45 \\
GCATSL (2021) & 9.05 $\pm$ 1.89 & 9.50 $\pm$ 1.86 & 10.41 $\pm$ 0.92 & 12.28 $\pm$ 0.87 & 73.47 $\pm$ 0.86 & 69.80 $\pm$ 0.74 \\
SLMGAE (2021) & 23.70 $\pm$ 0.47 & 27.58 $\pm$ 0.60 & 31.63 $\pm$ 0.92 & 44.80 $\pm$ 1.74 & 86.55 $\pm$ 1.18 & 87.25 $\pm$ 1.22 \\
MGE4SL (2021) & 20.96 $\pm$ 0.67 & 23.19 $\pm$ 0.64 & $\underline{33.64} \pm 0.62$ & 41.63 $\pm$ 0.41 & 85.31 $\pm$ 0.53 & 85.68 $\pm$ 0.49 \\
KG4SL (2021) & 16.23 $\pm$ 0.69 & 19.10 $\pm$ 0.95 & 19.89 $\pm$ 1.57 & 29.90 $\pm$ 2.23 & 79.17 $\pm$ 0.94 & 80.88 $\pm$ 0.84 \\
NSF4SL (2022) & 18.91 $\pm$ 0.82 & 21.27 $\pm$ 0.74 & 32.06 $\pm$ 2.46 & 40.23 $\pm$ 1.96 & 81.13 $\pm$ 0.38 & 82.72 $\pm$ 0.40 \\
SLGRN (2025) & 21.98 $\pm$ 0.75 & 25.23 $\pm$ 0.55 & 31.11 $\pm$ 0.61 & 41.80 $\pm$ 0.97 & 84.22 $\pm$ 1.24 & 84.58 $\pm$ 1.30 \\
KG-SLomics (2025) & 21.51 $\pm$ 0.13 & 24.42 $\pm$ 0.30 & 32.16 $\pm$ 0.70 & 41.55 $\pm$ 1.08 & 85.14 $\pm$ 1.41 & 85.17 $\pm$ 1.79 \\
GiGCN (2026) & 22.47 $\pm$ 0.36 & 25.37 $\pm$ 0.75 & 33.46 $\pm$ 0.56 & 43.07 $\pm$ 1.82 & 86.65 $\pm$ 3.43 & 86.89 $\pm$ 3.37 \\
MSITN (2026) & 23.08 $\pm$ 0.37 & 26.18 $\pm$ 0.32 & 33.30 $\pm$ 0.59 & 43.44 $\pm$ 0.49 & 87.50 $\pm$ 0.61 & 87.76 $\pm$ 0.72 \\
MuSL (2026) & $\underline{27.99} \pm 6.81$ & $\underline{32.25} \pm 7.40$ & 33.11 $\pm$ 9.19 & 42.97 $\pm$ 11.46 & 83.04 $\pm$ 2.68 & 80.50 $\pm$ 9.06 \\
\midrule
EXP2SL (2020) & 21.61 $\pm$ 0.71 & 23.53 $\pm$ 1.15 & 30.59 $\pm$ 0.75 & 37.49 $\pm$ 2.22 & 75.38 $\pm$ 1.46 & 74.86 $\pm$ 3.13 \\
SBSL (2022) & 16.35 $\pm$ 0.43 & 18.29 $\pm$ 0.39 & 23.54 $\pm$ 0.72 & 31.18 $\pm$ 0.65 & 76.48 $\pm$ 0.30 & 74.78 $\pm$ 0.39 \\
MVGCN-iSL (2023) & 21.54 $\pm$ 0.66 & 23.48 $\pm$ 1.02 & 32.80 $\pm$ 0.62 & 39.57 $\pm$ 2.11 & 77.35 $\pm$ 5.82 & 75.71 $\pm$ 8.06 \\
SLWise (2023) & 20.94 $\pm$ 0.67 & 24.96 $\pm$ 0.72 & 32.39 $\pm$ 0.51 & 46.01 $\pm$ 0.67 & $\mathbf{89.28} \pm 0.50$ & $\mathbf{89.59} \pm 0.42$ \\
MLEC-iSL (2024) & 22.19 $\pm$ 1.78 & 26.02 $\pm$ 1.93 & 33.53 $\pm$ 1.53 & $\underline{46.41} \pm 4.17$ & 87.80 $\pm$ 4.49 & 87.92 $\pm$ 5.06 \\
ELISL (2024) & 21.18 $\pm$ 0.27 & 24.06 $\pm$ 0.32 & 29.70 $\pm$ 0.37 & 40.10 $\pm$ 0.38 & 81.10 $\pm$ 0.55 & 80.66 $\pm$ 0.52 \\
\midrule
CRP4SL & $\mathbf{33.59} \pm 0.69$ & $\mathbf{37.04} \pm 0.62$ & $\mathbf{41.28} \pm 0.64$ & $\mathbf{54.07} \pm 0.33$ & $\underline{88.35} \pm 0.37$ & $\underline{89.22} \pm 0.36$ \\
\bottomrule
\end{tabular}
\end{table*}

Table~\ref{tab:performance_comparison} reports five-fold cross-validation results for CRP4SL and 19 baselines. 
CRP4SL achieves the best mean performance on all four ranking metrics, reaching 33.59\% and 37.04\%  in NDCG@10 and NDCG@50, and 41.28\% and 54.07\% in Recall@10 and Recall@50, respectively. 
Compared with the best performing baseline by mean score for each metric, namely, MuSL for NDCG@10 and NDCG@50, 
MGE4SL for Recall@10, and MLEC-iSL for Recall@50, CRP4SL improves these metrics by 20.0\%, 14.9\%, 22.7\%, and 16.5\%, respectively.

On the classification task, CRP4SL remains competitive, achieving an F1 of 88.35\% and ACC of 89.22\%, ranking second behind SLWise (89.28\% and  89.59\%, respectively). 
This gap is expected, as the classification threshold is fixed by maximizing validation F1 and thus does not directly inherit our ranking advantage. 
The performance gaps are also small.

\subsection{Verification of Hidden SL Recovery}

To evaluate hidden SL recovery, we consider three groups of gene pairs, namely,  SL pairs labeled as positive during training (\emph{Known}), SL pairs whose labels are masked during training (\emph{Hidden}), and pairs experimentally identified as non-SL (\emph{Non-SL}).
We further compare CRP4SL with SLWise and EXP2SL, two representative methods that also exploit functional perturbation data and employ BCE- and BPR-based supervision, respectively.

\begin{figure}
    \centering
    \includegraphics[width=\columnwidth]{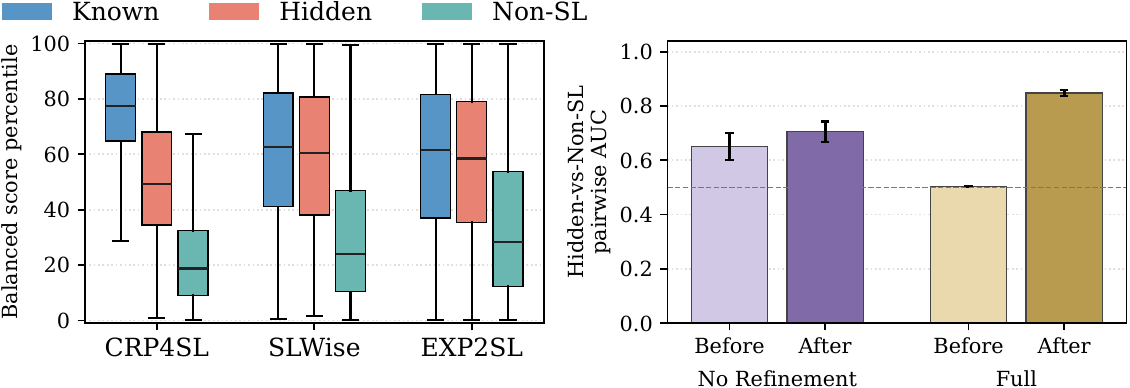}
    \caption{Hidden SL recovery analysis. 
    Left: Balanced score percentile distributions of Known, Hidden, and Non-SL pairs across methods. 
    Right: Hidden-vs-Non-SL pairwise AUC before and after  propagation for the no refinement variant and CRP4SL.}
    \label{fig:hidden_sl_recovery}
\end{figure}

Fig.~\ref{fig:hidden_sl_recovery} (left) presents the distributions of balanced score percentiles. 
For each gene pair, we compute its percentile rank within each of the 3 groups and average the 3 ranks with equal weights, so that the comparison is not dominated by the differing group sizes, and higher values indicate higher relative ranking positions. 
CRP4SL exhibits a clearer separation between Hidden and Non-SL pairs, while SLWise and EXP2SL show substantial overlap between these groups, suggesting limited ability to distinguish hidden SL interactions from non-SL pairs. 
Some overlap between Known and Hidden is expected, as both groups consist of true SL interactions.

Fig.~\ref{fig:hidden_sl_recovery} (right) reports the Hidden-vs-Non-SL pairwise AUC, defined as the probability that a randomly selected Hidden pair receives a higher score than a randomly selected Non-SL pair, with ties counted as half. 
Without refinement, propagation increases the Hidden-vs-Non-SL pairwise AUC from $0.652\pm0.050$ to $0.705\pm0.037$. 
With refinement, the AUC rises from approximately $0.50$ before propagation to $0.848\pm0.010$ afterward.
The decrease in AUC before propagation may partly arise because refinement penalizes high scores for sampled unlabeled pairs, potentially reducing the ranking advantage of some hidden SL pairs. 
Nevertheless, the higher AUC after propagation ($0.848$ vs.\ $0.705$) suggests that refinement makes BF-based scores better suited to propagation over the
known SL network.

\subsection{Sensitivity to Margin Thresholds}
We investigate the sensitivity of CRP4SL to the two margin thresholds, $m^{\mathrm{unlabel}}$ and $m^{\mathrm{know}}$, in the dual-threshold margin supervision. 
Within each fold, we rank Hidden pairs and Non-SL controls together and compute Pooled NDCG@10, treating Hidden pairs as relevant and averaging over ties.

\begin{figure}
    \centering
    \includegraphics[width=\columnwidth]{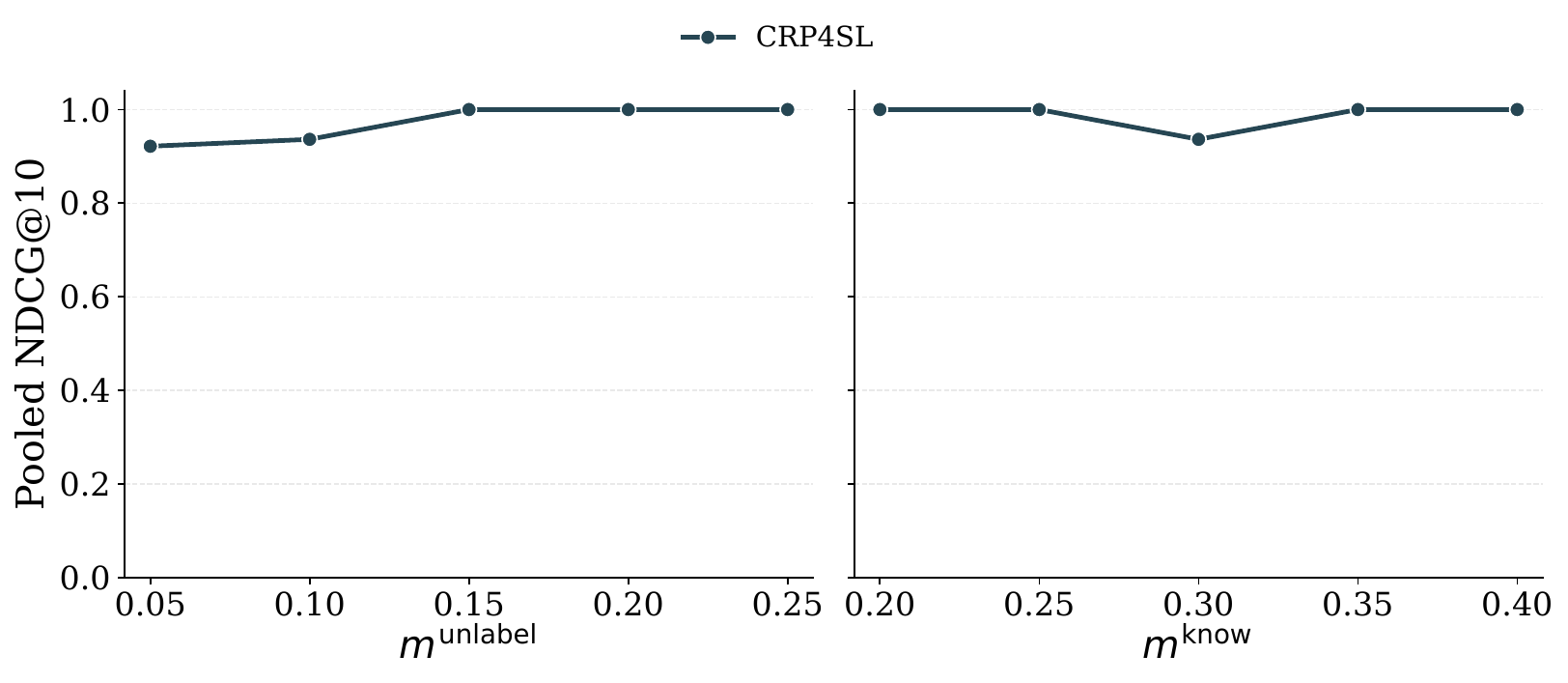}
    \caption{
Sensitivity of Pooled NDCG@10 to the two margin thresholds,
$m^{\mathrm{unlabel}}$ for unlabeled pairs and $m^{\mathrm{know}}$ for known SL pairs.
    }
    \label{fig:margin_sensitivity}
\end{figure}

We vary one threshold at a time while holding the other at its default value.
With $m^{\mathrm{know}}=0.30$, Pooled NDCG@10 reaches 1.00 at
$m^{\mathrm{unlabel}}=0.15$ and stays at 1.00 for the larger values tested
(Fig.~\ref{fig:margin_sensitivity}, left).
With $m^{\mathrm{unlabel}}=0.10$, it ranges from 0.94 to 1.00, with a dip at
$m^{\mathrm{know}}=0.30$ (right).
The thresholds determine when penalties apply without prescribing exact target scores. Moderate changes in either threshold may therefore leave many pairs unpenalized, partly explaining the relative stability of ranking performance.

\subsection{Effectiveness of Graph Propagation}
\label{subsec:score_construction_ablation}
To evaluate the contribution of SL network propagation, we compare six scoring schemes on the same folds. 
(1) CRP4SL propagates the normalized score vectors over the training SL network and
computes the final scores as in \eqref{eq:propagate}--\eqref{eq:final_score}. 
(2) Raw~$\hat{\mathbf{L}}$ uses the refined scores directly.
(3) Functional-only applies the same normalization, symmetrization, and logarithmic
transformation as CRP4SL but omits propagation.
(4) Topo2Hop uses $\mathbf A\mathbf D^{-1}\mathbf A$ alone, weighting each shared SL
partner by the inverse of its degree.
(5) Topo2HopAdj uses the row-normalized adjacency matrix of the training SL network as
the input to two-hop propagation. 
(6) Late Fusion computes a weighted average of the
percentile ranks from Raw~$\hat L$ and either Topo2Hop
or Topo2HopAdj. We select the combination with the
highest validation NDCG@10.

\begin{figure}
    \centering
    \includegraphics[width=\columnwidth]
    {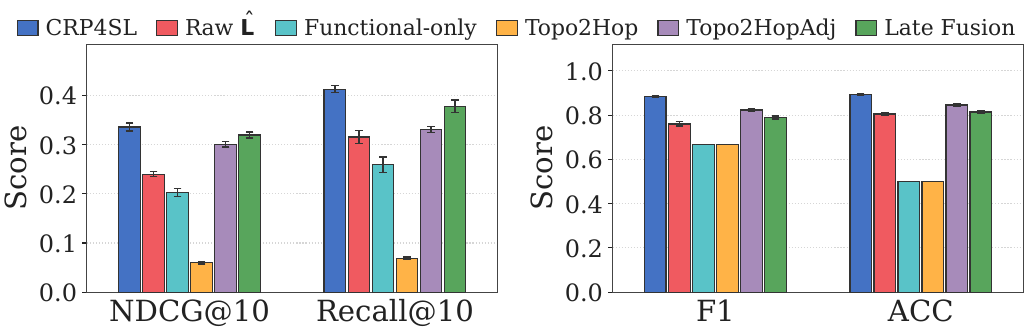}
    \caption{Effectiveness of graph propagation. 
    Left: ranking performance measured by NDCG@10 and Recall@10.
    Right: classification performance measured by F1 and
    ACC.
    }
    \label{fig:structured_fusion}
\end{figure}

As shown in Fig.~\ref{fig:structured_fusion}, CRP4SL achieves the best performance across all four metrics, reaching 0.3359 NDCG@10, 0.4128 Recall@10, 0.8835 F1, and 0.8922 ACC. 
Compared with Raw $\hat{\mathbf L}$, it improves NDCG@10 and Recall@10 by 40.1\% and 30.8\%, respectively, demonstrating the benefit of incorporating network topology. 
Topo2HopAdj achieves an NDCG@10 of 0.3008 and a Recall@10 of 0.3308.
By propagating refined scores, CRP4SL improves these scores to 0.3359 and 0.4128, respectively. 
Late Fusion also falls short of CRP4SL, achieving 0.3196 NDCG@10 and 0.3780 Recall@10. 
These results support propagating refined scores between genes that share SL partners.
Such genes may lie in the same pathway branch and thus share additional SL partners in a compensatory pathway.

\subsection{Contribution of Measured Perturbation Responses}
We compared CRP4SL with CRP4SLw/oResponses, which omits $\mathcal D^{\mathrm{resp}}$ and the BF-based scores.
In this variant, a graph encoder combines learnable gene embeddings with gene features and propagates the resulting representations over the training SL network.
An inner-product decoder then scores each gene pair using the propagated representations.
We train this variant using binary cross-entropy.

\begin{figure}
    \centering
    \includegraphics[width=\columnwidth]{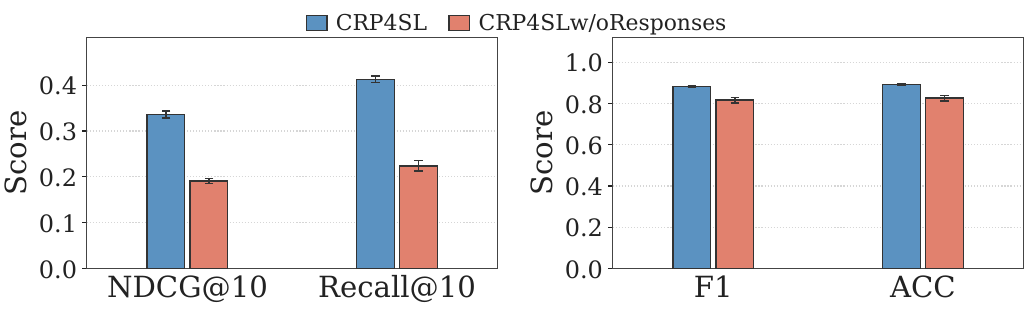}
    \caption{
    Contribution of measured perturbation responses.
    Left: ranking performance measured by NDCG@10 and Recall@10.
    Right: classification performance measured by F1 and ACC.
    }
    \label{fig:response_contribution}
\end{figure}

As shown in Fig.~\ref{fig:response_contribution}, CRP4SL consistently outperforms CRP4SLw/oResponses across all four metrics.
Specifically, it improves NDCG@10 and Recall@10 by 76.0\% and 84.4\%, respectively, while increasing F1 from 0.82 to 0.88 and ACC from 0.83 to 0.89. 
These results demonstrate that measured perturbation responses complement gene features and the known SL network in SL prediction.

\subsection{Effects of Dual-Threshold Margin Supervision and Bliss Regularization}
We conduct a 2$\times$2 factorial ablation to disentangle the contributions of dual-threshold margin supervision and Bliss regularization, as summarized in Table~\ref{tab:margin_bliss_ablation}. 
All four configurations retain the same perturbation response model and response loss. 
We independently enable or disable the margin loss and one-sided Bliss penalty. 
After training, we apply the same SL network propagation procedure to all four configurations.

\begin{table}
    \centering
    \caption{
    Ablation configurations for dual-threshold margin supervision and Bliss regularization.
    }
    \label{tab:margin_bliss_ablation}
    \scriptsize
    \setlength{\tabcolsep}{3pt}
    \renewcommand{\arraystretch}{1.12}
    \begin{tabular}{cc|c}
        \toprule
        \shortstack{SL Margin\\Supervision}
        & \shortstack{Bliss\\Regularization}
        & Configuration \\
        \midrule
        \xmark  & \xmark
        & \textit{\shortstack{Response loss only}} \\

        \cmark & \xmark
        & \textit{Response + margin} \\

        \xmark & \cmark
        & \textit{Response + Bliss} \\

        \cmark & \cmark
        & Full CRP4SL \\
        \bottomrule
    \end{tabular}
\end{table}

\begin{figure}
    \centering
    \includegraphics[width=\columnwidth]{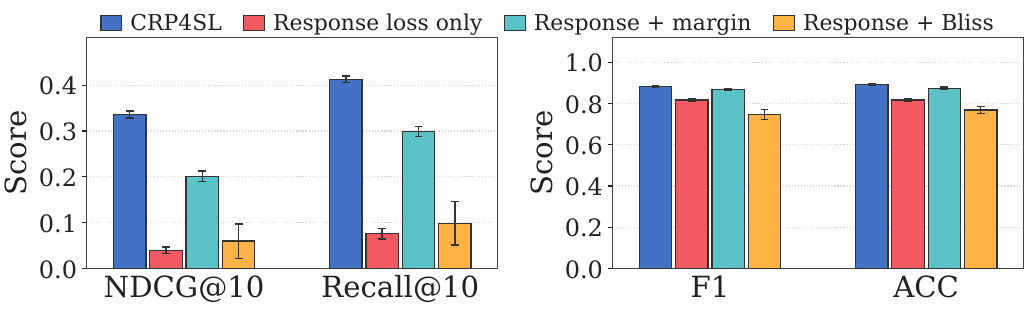}
    \caption{
    Effects of dual-threshold margin supervision and Bliss regularization.
    Left: ranking performance measured by NDCG@10 and Recall@10.
    Right: classification performance measured by F1 and ACC.
    }
    \label{fig:margin_bliss}
\end{figure}

As shown in Fig.~\ref{fig:margin_bliss}, adding margin supervision yields substantial improvements over the response-only baseline, increasing NDCG@10 from approximately 0.04 to 0.2 and Recall@10 from 0.08 to 0.3.
These gains support our rationale for encouraging positive scores for known SL pairs while limiting how much high-scoring unlabeled pairs can dilute their contributions during propagation. 
By contrast, Bliss regularization alone produces only modest improvements, raising NDCG@10 from 0.04 to 0.06 and Recall@10 from 0.08 to 0.1. 
This suggests that constraining excessive positive deviations from the Bliss baseline alone is insufficient for effective ranking. 
Combining both components achieves the best overall performance, reaching 0.34 NDCG@10 and 0.41 Recall@10, with F1 and ACC of 0.88 and 0.89, respectively.
It also slightly improves classification performance over Response + margin (0.87 F1 and 0.87 ACC).
Overall, Bliss regularization yields larger ranking gains when combined with margin supervision, suggesting that the two components are complementary.

\subsection{Computational Efficiency Analysis}
\label{subsec:computational_efficiency}
\begin{table*}[t]
    \centering
    \caption{
Model size and computational efficiency. All metrics except parameter count are reported as mean ± standard deviation across five folds.
    }
    \label{tab:efficiency}
    \scriptsize
    \setlength{\tabcolsep}{3pt}
    \renewcommand{\arraystretch}{1.12}
    \resizebox{\textwidth}{!}{%
    \begin{tabular}{lrrrrrr}
        \hline
        Method
        & \shortstack{\# Params\\(million)}
        & \shortstack{Training time\\(min)}
        & \shortstack{GPU peak\\(GiB)}
        & \shortstack{Peak host RSS\\(GiB)}
        & \shortstack{Inference\\(ms/query)}
        & NDCG@10 \\
        \hline

        DDGCN
        & 5.1717
        & $\mathbf{8.4286 \pm 0.2555}$
        & $0.5025 \pm 0.0000$
        & $\underline{2.8732} \pm 0.0136$
        & $\underline{0.1728} \pm 0.0022$
        & $\underline{0.2290} \pm 0.0066$ \\

        KG4SL
        & 13.8993
        & $22.1791 \pm 0.8884$
        & $1.0460 \pm 0.0000$
        & $2.9769 \pm 0.0111$
        & $18.9651 \pm 0.1709$
        & $0.1623 \pm 0.0069$ \\

        SLWise
        & $\mathbf{0.1796}$
        & $26.5730 \pm 16.3831$
        & $\underline{0.3430} \pm 0.0000$
        & $\mathbf{2.8269 \pm 0.0132}$
        & $1.0187 \pm 0.0105$
        & $0.2094 \pm 0.0067$ \\

        CRP4SL
        & \underline{2.6936}
        & $\underline{10.5611} \pm 0.2345$
        & $\mathbf{0.2009 \pm 0.0003}$
        & $4.6488 \pm 0.0575$
        & $\mathbf{0.1671 \pm 0.0069}$
        & $\mathbf{0.3359 \pm 0.0069}$ \\
        \hline
    \end{tabular}%
    }
\end{table*}

We compared CRP4SL with DDGCN, KG4SL, and SLWise in terms of model size, training time,
peak memory usage, and inference latency under the same experimental conditions.
Table~\ref{tab:efficiency} shows that CRP4SL has 2.69 million parameters, fewer than
DDGCN and KG4SL but more than SLWise. 
Its training time is 10.56 min, approximately 25.3\% longer than DDGCN but substantially shorter than KG4SL and SLWise. 
CRP4SL has the lowest mean peak GPU memory allocation (0.2009~GiB) but the highest mean peak Resident Set Size (RSS) in host memory (4.6488~GiB). 
After precomputation, CRP4SL has the lowest mean inference latency for full-catalog
scoring (0.1671~ms per query), which is close to that of DDGCN (0.1728~ms per query). 
Overall, CRP4SL achieved the highest NDCG@10 among the four methods while maintaining low GPU memory usage and fast inference after precomputation, with mean peak host memory usage remaining below 5~GiB.

\subsection{Case Study}

We evaluated whether CRP4SL can prioritize experimentally supported genetic interactions when direct perturbation measurements are unavailable. 
We chose PARP7 because it has known SL partners but no pairwise measurements in our response dataset. 
Using the model trained in the first fold, we rank 9,818 unlabeled candidate partners of PARP7. 
The candidate set includes 11 PARP7 partners identified in an independent CRISPR screen (Supplementary Table~4 of Fong et al.~\cite{fong2025multilineage}) but not annotated as SL partners of PARP7 in SLBenchmark.

\begin{figure}
    \centering
    \includegraphics[width=\columnwidth]
    {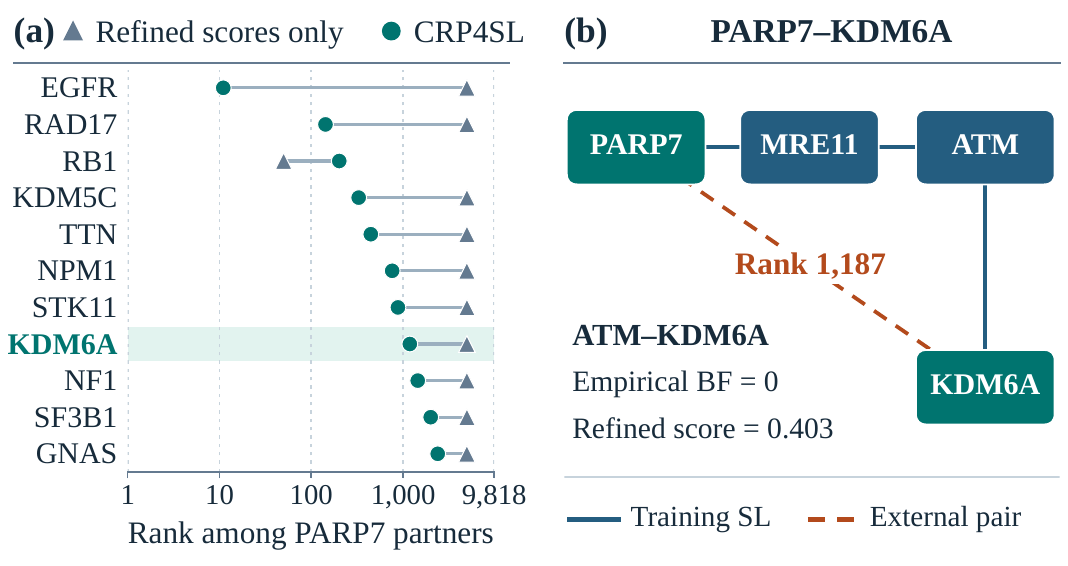}
    \caption{PARP7 partner prioritization in the first fold. 
    (a) Ranks of the 11 experimentally supported PARP7 partners based on refined scores alone and on the final CRP4SL scores.  (b) One of the five propagation paths from ATM--KDM6A to PARP7--KDM6A via the shared SL partner MRE11, which has the largest inverse-degree weight among the five shared partners.}
    \label{fig:parp7_case}
\end{figure}

As shown in Fig.~\ref{fig:parp7_case}(a), 10 of the 11
partners are tied before propagation (Refined scores only),
sharing a midrank of 4,970 (positions 122--9,818).
CRP4SL resolves this tie and ranks all 10 higher, placing
EGFR at rank 11 and KDM6A at rank 1,187. 
RB1 falls from rank 50 to 202. 
Overall, five of the 11 partners rank in the top 5\% with CRP4SL.

To illustrate how refinement and propagation work together,
we focus on the PARP7--KDM6A pair.  
Among all propagation paths connecting PARP7 and KDM6A, we first identified  those carrying positive refined scores from known SL pairs with zero empirical BF scores.
Eight paths meet this criterion. 
Fig.~\ref{fig:parp7_case}(b) illustrates one such path, PARP7--MRE11--ATM--KDM6A, where ATM--KDM6A has an empirical BF score of zero and a refined score of 0.403.  
To quantify the contribution of these eight paths, we sum the scores propagated along these eight paths and divide by the total score propagated across all paths in both directions. 
If the zero empirical BF scores of the corresponding known SL pairs were used directly, these eight paths would contribute nothing. 
After refinement, however, these eight paths account for 33.9\% of the total propagation score for PARP7--KDM6A. 
This case illustrates how refinement and propagation enable known SL pairs with zero empirical BF scores to play a key role in ranking candidates lacking direct perturbation measurements.

\section{Conclusion}

In this work, we study synthetic lethality prediction under incomplete annotation and formulate SL as a joint potential-outcome event. 
The Boole--Fr\'echet inequality yields a valid and distribution-free lower bound on the SL probability.
However, this conservative bound may be zero or negligibly small even for true SL pairs. 
To mitigate this issue, CRP4SL combines score refinement with two-hop propagation over the known SL network. 
Experiments on SLBenchmark demonstrate that CRP4SL outperforms 19 baselines across all four ranking metrics.
The PARP7 case study further illustrates how refinement and propagation can turn known SL pairs with zero empirical BF scores into key contributors to the ranking of candidates lacking direct perturbation measurements.
One limitation of CRP4SL is that aggregating scores across experimental contexts may obscure cell-line-specific SL interactions. 
Future work will investigate how to use sparse perturbation measurements to adapt propagation over the shared SL network to individual cell lines and evaluate the resulting rankings against cell-line-specific screens.

\bibliography{citation}
\bibliographystyle{IEEEtran}

\end{document}